%% file: main.tex
\RequirePackage[svgnames]{xcolor}

\documentclass[11pt,letterpaper,logo]{mystyle}

\usepackage[all]{hypcap}
\usepackage[svgnames]{xcolor}
\usepackage[comma,authoryear,compress]{natbib}
\usepackage{hyperref}

\hypersetup{
    colorlinks = true,
    citecolor = {YaleBlue},
}

\input{math_commands.tex}

\usepackage{algorithm}
\usepackage{algorithmicx}
\usepackage{algpseudocode}
\usepackage{microtype}
\usepackage{graphicx}
\expandafter\def\csname ver@subfig.sty\endcsname{}
\usepackage{booktabs}
\usepackage{float}
\usepackage{bigstrut}

\usepackage{mathtools}
\usepackage{amsthm}
\usepackage{nicefrac}
\usepackage{enumitem}
\usepackage{subcaption}
\usepackage{graphicx,subfig}
\usepackage{cleveref}
\usepackage{bxcoloremoji}

\usepackage{needspace}
\usepackage{wrapfig}
\usepackage{placeins}
\usepackage[table]{xcolor}
\usepackage{multirow}

\usepackage[utf8]{inputenc}
\usepackage[T1]{fontenc}
\usepackage{url}
\usepackage{stackengine}
\usepackage[font=small,labelfont=bf]{caption}
\usepackage{color}
\usepackage{adjustbox}
\usepackage{rotating}
\usepackage{makecell}

\input{macro}

\definecolor{mygreen}{HTML}{F0ECF8}
\definecolor{DRATableHead}{HTML}{EAF1FA}
\definecolor{DRATableGroup}{HTML}{F4F6FA}
\definecolor{DRATableInk}{HTML}{405475}
\definecolor{DRATableRule}{HTML}{A4B1C4}
\usepackage{tabularx}
\newcommand{\DRATableStyle}{%
  \small\renewcommand{\arraystretch}{1.22}%
  \setlength{\tabcolsep}{5pt}%
  \arrayrulecolor{DRATableRule}%
  \setlength{\heavyrulewidth}{0.8pt}%
  \setlength{\lightrulewidth}{0.4pt}%
}
\newcommand{\DRAHead}[1]{\textcolor{DRATableInk}{\textbf{#1}}}
\newcommand{\DRAScore}[2]{\shortstack{#1\\[-1pt]{\scriptsize\textcolor{DRATableInk}{(#2)}}}}

\title{From States to Transitions: Revisiting Representation Alignment in World-Action Models}

\runningtitle{From States to Transitions: Revisiting Representation Alignment in World-Action Models}

\author[1,2]{Zhihao Xie$^{*}$}
\author[2]{Yuanhao Wang$^{*}$}
\author[3]{Jingxin Wang}
\author[2]{Yuxin Cheng}
\author[1,4]{Ziyang Ye}
\author[5]{Haobo Li}
\author[2]{Yanzhe Wu}
\author[1]{Boyao Han}
\author[6]{Evelyn Zhang}
\author[1,6]{Junchao Huang}
\author[2]{Junfeng Wu}
\author[3]{Xinting Hu}
\author[1,6]{Li Jiang$^{\dagger}$}

\affil[1]{The Chinese University of Hong Kong, Shenzhen}
\affil[2]{Huazhong University of Science and Technology}
\affil[3]{University of Science and Technology of China}
\affil[4]{Jilin University}
\affil[5]{Shanghai Jiao Tong University}
\affil[6]{SLAI}

\begin{document}

\input{sections/abstract}

\maketitle
\vspace{1mm}

\input{sections/teaser_figure}

\clearpage
\input{sections/introduction}

\input{sections/relatedwork}
\input{sections/method}
\input{sections/experiments}

\input{sections/conclusion}

\clearpage
\bibliography{main}

\end{document}

%% file: math_commands.tex
\usepackage{bm}

\def\eqref#1{equation~\ref{#1}}

\def\1{\bm{1}}

\DeclareMathAlphabet{\mathsfit}{\encodingdefault}{\sfdefault}{m}{sl}
\SetMathAlphabet{\mathsfit}{bold}{\encodingdefault}{\sfdefault}{bx}{n}

\newcommand{\E}{\mathbb{E}}



%% file: macro.tex
\newcommand{\x}{\mathbf{x}}

\ifdefined\E\else\DeclareMathOperator*{\E}{\mathbb{E}}\fi

\definecolor{blanchedalmond}{rgb}{1.0, 0.92, 0.8}
\definecolor{carmine}{rgb}{0.59, 0.0, 0.09}
\definecolor{lightblue}{rgb}{0.22,0.45,0.70}%

\renewcommand{\mathbf}{\boldsymbol}

\makeatletter
\def\Ddots{\mathinner{\mkern1mu\raise\p@
\vbox{\kern7\p@\hbox{.}}\mkern2mu
\raise4\p@\hbox{.}\mkern2mu\raise7\p@\hbox{.}\mkern1mu}}
\makeatother

\definecolor{amaranth}{rgb}{0.9, 0.17, 0.31}
\definecolor{antiquebrass}{rgb}{0.8, 0.58, 0.46}
\definecolor{antiquefuchsia}{rgb}{0.57, 0.36, 0.51}
\definecolor{chromeyellow}{rgb}{0.31, 0.47, 0.26}

%% file: sections/abstract.tex
\begin{abstract}
World-Action Models (WAMs) adapt pretrained video generators for robot manipulation, but pixel-level future prediction entangles action-induced visual changes with scene appearances unrelated to the action, making control brittle under visual distribution shifts. 
Aligning policies with future static representation, such as semantic or geometric features, offers an alternative source of supervision, but these representations may still retain irrelevant background information.
We propose \textbf{DRAWAM}, which disentangles physical dynamics from visual appearance through \textcolor[HTML]{F04FA6}{D}ynamic \textcolor[HTML]{329DFA}{R}epresentation \textcolor[HTML]{A855F7}{A}lignment.
DRAWAM uses learnable action queries to predict latent action targets provided by a pretrained Unified Latent Action Model (UniLAM). UniLAM integrates semantic and geometric transitions into a single latent action space for alignment, providing the policy with comprehensive and robust dynamic guidance. 
Experiments show that DRAWAM achieves strong in-distribution performance on the standard LIBERO benchmark and robust zero-shot OOD generalization on LIBERO-Plus and real-world robot deployments. In particular, DRAWAM attains an 83.7\% average success rate on LIBERO-Plus, improving over the Fast-WAM-Joint baseline by 9.7\%. Code will be released.
\end{abstract}

%% file: sections/teaser_figure.tex
\begin{figure}[H]
\centering
\includegraphics[width=\linewidth]{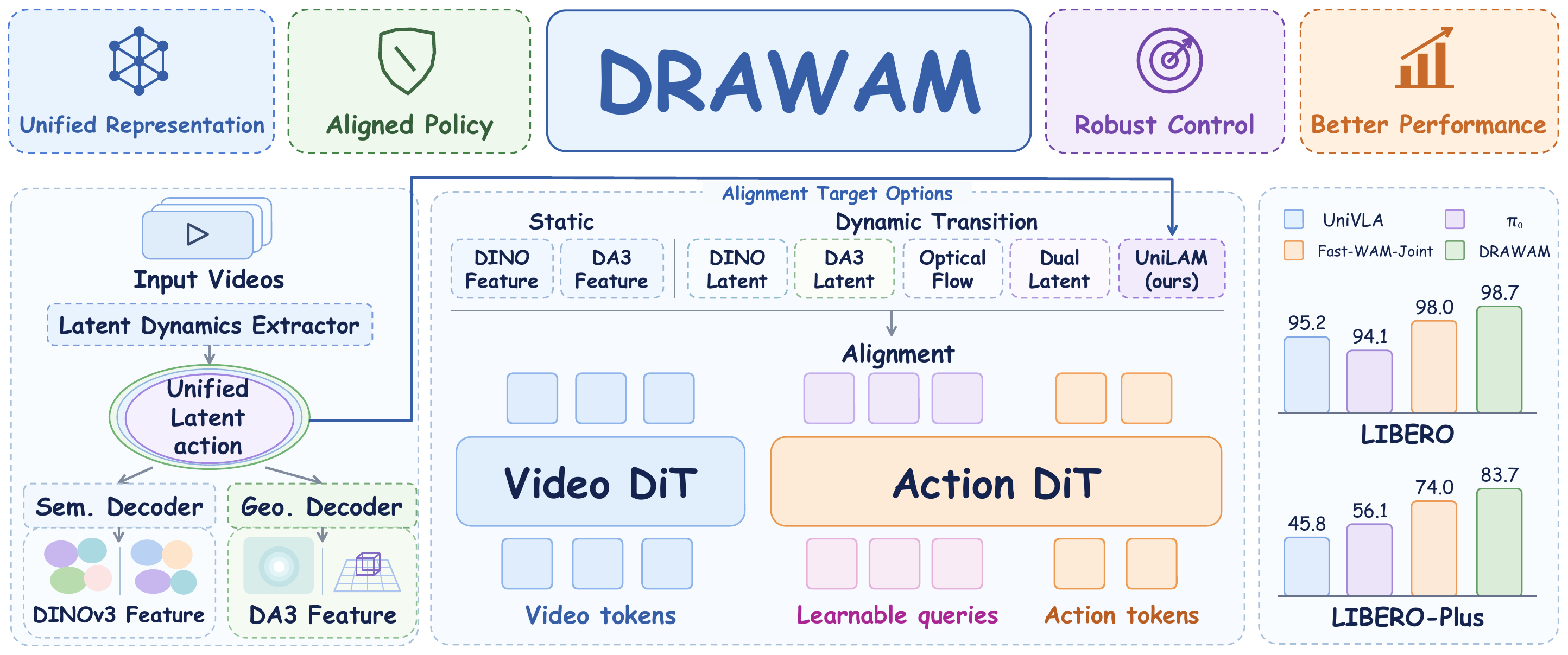}
\caption{\textbf{Overview of DRAWAM.} \textbf{(Left):} We extract a unified latent action by fusing semantic and geometric transitions. \textbf{(Middle):} The Action DiT aligns learnable queries with this unified target, decoupling physical control from task-irrelevant visual generation. \textbf{(Right):} DRAWAM achieves state-of-the-art robustness on both ID (LIBERO) and OOD (LIBERO-Plus) benchmarks.}
\label{fig:comparison}
\end{figure}

%% file: sections/introduction.tex
\section{Introduction}
World-Action Models (WAMs) \citep{yuan2026dreamwam,yuan2026fast,ye2026dreamzero,wang2026openwam,liao2026genie} leverage pretrained video generators for robot manipulation, transferring their learned visual and motion priors to action generation. However, their reliance on pixel-level future prediction entangles action-induced visual changes with scene appearance unrelated to the action \citep{yuan2026dreamwam,chen2026flowwam}. This entanglement can make policies sensitive to changes in lighting, background textures, and other visual conditions, even when the task and required behavior remain unchanged. As a result, visual distribution shifts can disrupt action generation and undermine control robustness \citep{wang2026stwam,yan2026robust}.

To address this limitation, recent methods \citep{yuan2026dreamwam,yan2026robust} attempt to improve robustness by aligning the policy with future depth maps or high-level semantic features. 
We refer to these approaches as \textit{static representation alignment}: their targets describe the scene at a given time, rather than the transition between observations.
Although more structured than pixels, these representations still encode task-irrelevant background information and may fail to eliminate the errors induced by appearance change. 
In contrast, we propose \textit{dynamic representation alignment}, which supervises policies with latent representations of the transition between current and future observations (\textit{i.e.}, latent actions). By emphasizing how the scene changes rather than its full future appearance, these transition targets can reduce the influence of static visual context and isolate the most useful action cues, providing more focused guidance for robust action generation.






Motivated by this insight, we introduce \textbf{DRAWAM}, a framework that isolates physical dynamics from visual appearance through \textcolor[HTML]{F04FA6}{D}ynamic \textcolor[HTML]{329DFA}{R}epresentation \textcolor[HTML]{A855F7}{A}lignment. 
Specifically, DRAWAM prepends learnable query tokens to the action sequence and aligns their output representations with latent action targets extracted from observation pairs. To identify suitable targets, we systematically explore semantic and geometric transition representations. We find that semantic transitions offer greater robustness to lighting, background, and noise variations, while geometric transitions provide better spatial understanding and resilience under camera viewpoint shifts. 

To integrate these complementary properties into a single dynamic representation, we propose \textbf{UniLAM}, a unified latent action model designed to combine appearance robustness with spatial awareness. UniLAM learns a shared latent action through joint reconstruction of future semantic and geometric features, conditioned on current-frame features. During policy training, DRAWAM aligns its learnable queries with the shared latent actions provided by the frozen UniLAM, giving the action stream a unified supervision signal that captures both semantic and geometric changes.


Extensive experiments demonstrate the effectiveness of DRAWAM.
On the standard LIBERO benchmark \citep{liu2023libero},
DRAWAM achieves an average success rate of 98.7\%,
attaining state-of-the-art in-distribution (ID) performance
among the evaluated methods.
On the challenging OOD benchmark LIBERO-Plus
\citep{fei2025liberoplus}, DRAWAM reaches an average
success rate of 83.7\%, outperforming Fast-WAM-Joint
by 9.7 percentage points, and DRAWAM-uncond reaches 79.8\%,
8.0 points above the released Fast-WAM checkpoint.
Real-world robot experiments further demonstrate strong
zero-shot robustness to unseen lighting and background
texture variations.

In summary, our main contributions are as follows:
\vspace{-0.5em}
\begin{itemize}
    \setlength{\itemsep}{1pt}
    \setlength{\parsep}{0pt}
    \setlength{\parskip}{0pt}
    \item We propose \textbf{DRAWAM}, a framework that aligns learnable queries in the action stream with dynamic transition representations to improve robot control under visual distribution shifts.
    \item We systematically investigate the representation design space for WAMs and introduce \textbf{UniLAM}, which integrates complementary semantic and geometric transitions into a shared latent action for unified policy alignment.
    \item We demonstrate strong ID performance on LIBERO and improved zero-shot OOD robustness on LIBERO-Plus and real-world tasks under lighting and background texture shifts.
\end{itemize}

%% file: sections/relatedwork.tex
\section{Related Works}
\textbf{World Action Models.} World Action Models (WAMs) \citep{yuan2026dreamwam,yuan2026fast,wang2026stwam,wang2026repwam,ye2026dreamzero,yang20264d,zhang2026qwen} combine pretrained video generation models with action-generation modules, using video prediction as an intermediate reasoning medium to guide robot manipulation. Representative approaches include DreamZero \citep{ye2026dreamzero} and LingBot-VA \citep{li2026longbot}, which jointly model future video and robot actions, while Fast-WAM \citep{yuan2026fast} omits explicit future-video generation during deployment to improve inference efficiency. However, beyond the differences in their inference paradigms, most of these methods still optimize representations primarily toward pixel-level generation fidelity. This design may cause action generation to be affected by task-irrelevant visual factors, such as illumination and sensor noise. DRAWAM explores this question through auxiliary supervision derived from latent representations of observation transitions.

\textbf{Representation Alignment in Video Models and WAMs.} Researchers have increasingly begun to explore the distillation of auxiliary world knowledge \citep{assran2025vjepa2,murlabadia2026vjepa2_1,oquab2023dinov2,simeoni2025dinov3,lin2025depth} into video generation models \citep{xie2026videorae,zhang2025videorepa,wu2026geometry,yu2025repa,ye2026worldcast} and world action models \citep{wang2026repwam,ma2026geosem}. In the field of video generation, works such as VideoREPA \citep{zhang2025videorepa} and Geometry Forcing \citep{wu2026geometry} align generative models with features from foundation models that capture semantic, geometric, and other forms of structured information. In the domain of action world models, WAM4D \citep{li2026wam4d} and X-WAM \citep{guo2026xwam} have begun incorporating geometric information for representation alignment, while ST-WAM \citep{wang2026stwam} seeks to obtain stable latent-state representations through semantic alignment. 
Different from these approaches, in this paper, we provide a systematic discussion on the impact of various representation alignment methods, and ultimately employ dynamic representation alignment for the World-Action Model (WAM) as a robust control solution.

\textbf{Latent Action Models.} Latent action models encode visual transitions into compact representations, enabling policy learning from videos without explicit action annotations. LAPA \citep{ye2025latentaction} learns discrete latent actions through a VQ-VAE objective for VLA pretraining, followed by adaptation to robot actions. UniVLA \citep{bu2025univla} learns task-centric latent actions in DINO feature space with language conditioning, supporting policy learning across embodiments and viewpoints. Motus \citep{bi2026motus} learns latent actions from optical flow within a unified framework for understanding, video generation, and control. VLA-JEPA \citep{sun2026vlajepa} and LaWAM \citep{chen2026lawam} further exploit future-feature prediction in visual latent spaces for policy learning, using it for predictive pretraining and latent-subgoal conditioning, respectively. Our work investigates how latent transitions should be constructed as alignment targets for the action stream of a generative WAM. UniLAM integrates semantic and geometric transitions into a shared code through conditional future-feature reconstruction, providing unified supervision for robust action generation without requiring the teacher at inference.

%% file: sections/method.tex
\section{Method}
\label{sec:method}
DRAWAM trains a 
world-action model
to predict compact representations of observation transitions alongside its action-generation objective. The key idea is to provide a shared target that captures changes in both semantic content and spatial structure. 
We first learn this target with UniLAM, which encodes an observation pair into one latent code used to reconstruct future semantic and geometric features. We then freeze UniLAM and align learnable queries in the policy with its outputs. 
Figure~\ref{fig:architecture} shows how this supervision enters the action stream. We describe the policy alignment first, followed by the construction of its target.

\subsection{Preliminaries}

At time $t$, a WAM receives an observation $o_t$ and a language instruction $l$, and generates a future video sequence and an action chunk $A_t=a_{t+1:t+H}$ of length $H$. Its video and action experts operate on visual latents from a pretrained video VAE and action tokens, respectively. We build on the Fast-WAM framework, which supports action-only denoising and joint denoising of actions and future visual latents.

Each expert is trained with flow matching. Let $x_1$ denote a clean training target and $x_0\sim\mathcal{N}(0,I)$ a noise sample. At noise time $\tau\in[0,1]$, the model receives $x_\tau=(1-\tau)x_0+\tau x_1$ and predicts the velocity toward the clean target:
\begin{equation}
    \ell_{FM}=\mathbb{E}_{\tau,x_0,x_1}
    \left[\left\|v_\theta(x_\tau,o_t,l,\tau)-(x_1-x_0)\right\|_2^2\right].
    \label{eq:flow_matching}
\end{equation}
Here, $x$ denotes the action or video target for the corresponding expert. We denote the base model's weighted combination of the two flow-matching losses by $\mathcal{L}_{FM}$. DRAWAM retains this objective and adds supervision for observation transitions through the action stream.

\subsection{DRAWAM Policy Alignment}
\input{figures/architecture_float}

\textbf{Transition targets.} A future-frame feature describes the scene at one endpoint. Our alignment target instead represents the transition between two observations. Given an observation pair separated by $\Delta$ steps, the frozen latent action model UniLAM (Section~\ref{sec:latent_action_extraction}) produces a deterministic target:
    \begin{equation}
        \bar z
        = f_{\mathrm{LAM}}(o_t,o_{t+\Delta})
        = \mu_\phi(o_t,o_{t+\Delta}).
        \label{eq:lam_extract}
    \end{equation}
    Here, $\mu_\phi$ is the posterior mean predicted by UniLAM, and $\bar z\in\mathbb{R}^{32}$ is the policy-alignment target. UniLAM learns this representation through conditional future-feature reconstruction, as described in Section~\ref{sec:latent_action_extraction}. We apply the same encoder separately to each adjacent sampled-frame pair from each camera. In the LIBERO configuration, a 32-step action chunk with $\Delta=4$ yields eight transitions per camera and 16 targets across two cameras.

    \textbf{Queries in the action stream.} 
    We prepend a set of learnable queries to the action tokens, with one query assigned to each camera–interval pair.
    At noise time $\tau$, the queries pass through the Action DiT together with the noisy action chunk. They directly attend to current-frame visual tokens and interact bidirectionally with action tokens. For each query, a shared linear head projects its final hidden state $h^\tau$ into a latent action prediction, giving $\hat z^\tau=Wh^\tau+b$. Thus, each query predicts the transition assigned to its camera and interval, while its interaction with action tokens couples this prediction task to action generation.

    \textbf{Alignment supervision.} We match    query predictions to the frozen targets with a cosine loss:
    \begin{equation}
        \mathcal{L}_{align}
        = \mathbb{E}\left[1-\cos\left(\hat z^\tau,\bar z\right)\right].
        \label{eq:transition_alignment}
    \end{equation}
    The loss is averaged over valid query--target pairs, training examples, sampled noise, and flow-matching noise times. The targets are computed from recorded observation pairs during training, with no gradients passed to UniLAM. At deployment, the queries remain in the policy, but neither UniLAM nor recorded future observations are required. The same alignment design supports the action-only and joint video--action inference variants.

\subsection{Unified Latent Action Pre-training}
\label{sec:latent_action_extraction}
\input{figures/unilam_float}

As we will detail in our subsequent ablation studies, semantic and geometric latent action spaces exhibit distinct strengths and weaknesses in handling out-of-distribution environments. Motivated by the desire to synergize their complementary advantages, we introduce the Unified Latent Action Model (UniLAM). UniLAM constructs a single, cohesive transition target from two complementary feature spaces: DINOv3 supplies semantic features, and Depth Anything 3 supplies geometric features. We integrate them through a shared latent bottleneck. By constraining both future-feature decoders to reconstruct from the exact same latent code, the synergistic fusion of representations is explicitly learned before the target is ever passed to the downstream policy. Figure~\ref{fig:unilam} summarizes this teacher pre-training stage.

\textbf{Encoding an observation pair.} For each endpoint $s\in\{t,t+\Delta\}$, frozen encoders produce semantic and geometric patch features $F_s^m=\mathcal{E}_m(o_s)$, where $m\in\{\mathrm{sem},\mathrm{geo}\}$. We use DINOv3~\citep{simeoni2025dinov3} and DA3~\citep{lin2025depth}, align their spatial grids, and project their features to a common width. A QFormer-style encoder processes the features from both frames with a single learnable aggregation query. Its attention mask restricts direct interactions between semantic and geometric context tokens, while allowing the query to read both modalities across time. This teacher query aggregates an observed transition; it is distinct from the policy queries that predict transition targets during action denoising.

\textbf{A shared variational code.} The encoder output parameterizes a diagonal Gaussian posterior $q_\phi(z\mid o_t,o_{t+\Delta})$ with mean $\mu_\phi$ and standard deviation $\sigma_\phi$. During UniLAM pretraining, we sample a 32-dimensional code $z$ from this posterior using the reparameterization trick and use it to condition both future-feature decoders. After pretraining, we freeze UniLAM and use its posterior mean as the policy-alignment target defined in Eq.~(\ref{eq:lam_extract}). Thus, $z$ denotes a sampled code for teacher training, whereas $\bar z$ denotes the deterministic target for policy alignment.

\textbf{Learning transitions through conditional reconstruction.} Two modality-specific decoders predict future features from current features and the shared code:
$\widehat F_{t+\Delta}^{m}=D_m(F_t^m,z)$.
The current-frame input provides scene context directly to each decoder, while the bottleneck is encouraged to encode the additional information needed to predict the change. Both decoders receive the same $z$, requiring it to support semantic and geometric prediction jointly. We implement the decoders as separate AdaLN Transformers, with $z$ modulating their hidden states. An auxiliary head receives $z$ and the current proprioceptive state to predict the end-effector state change, adding explicit motion supervision to the feature-reconstruction task.

\subsection{Training Objective}

The training process of our framework is strictly decoupled into two stages: (1) pre-training the Unified Latent Action Model (UniLAM) and (2) optimizing the DRAWAM policy for joint generation and synergistic representation alignment.

\textbf{Stage 1: UniLAM Objective.} The unified LAM is designed to capture both semantic and geometric dynamics within a single, cohesive latent space. It is optimized via a joint feature reconstruction loss (reconstructing future representations), a KL-divergence loss $\mathcal{L}_{KL}$  to regularize the posterior $q_\phi$ toward a standard normal prior, and an auxiliary proprioceptive state-change prediction loss
    $\mathcal{L}_{aux}$ to encourage motion-related information in $z$
\begin{equation}
    \mathcal{L}_{LAM} = \mathcal{L}_{recon}^{sem} + \mathcal{L}_{recon}^{geo} + \lambda_{KL} \mathcal{L}_{KL} + \lambda_{aux} \mathcal{L}_{aux}
\end{equation}

\textbf{Stage 2: DRAWAM Policy Objective.}   Once trained, UniLAM is frozen, and its posterior mean provides the deterministic alignment target $\bar z$ defined in Eq.~\eqref{eq:lam_extract}. The DRAWAM policy is then optimized using a joint objective. It is supervised by the standard Flow-Matching loss $\mathcal{L}_{FM}$ for joint action and video generation. Simultaneously, the alignment loss $\mathcal{L}_{align}$ explicitly enforces dynamic transition consistency. The final objective is:
\begin{equation}
    \mathcal{L}_{policy} = \mathcal{L}_{FM} + \lambda_{align} \mathcal{L}_{align}
\end{equation}
This design provides the policy with a single alignment target that integrates semantic and geometric transitions, avoiding the need for separate modality-specific alignment objectives.

%% file: figures/architecture_float.tex
\begin{figure}[t!]
\centering
\includegraphics[width=\linewidth]{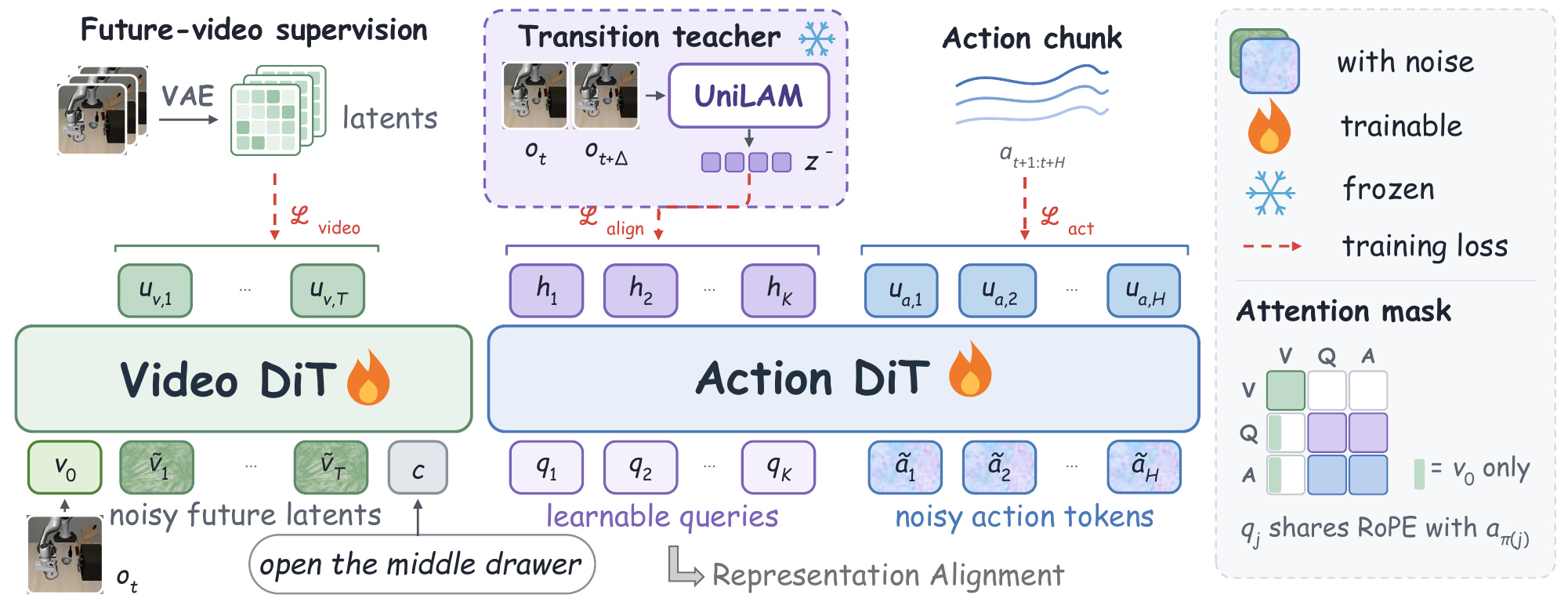}
\vspace{-1.5em} 
\caption{\textbf{DRAWAM policy training.} Video and Action DiTs predict their respective flow velocities. Learnable queries in the action stream are projected and aligned with the frozen UniLAM target $\bar{z}$ extracted from observation pairs. Red dashed arrows, flames, and snowflakes denote losses, trainable, and frozen modules, respectively. The attention mask restricts queries to current-frame visuals ($v_0$) while enabling full bidirectional interaction between queries and action tokens.}
\label{fig:architecture}
\end{figure}

%% file: figures/unilam_float.tex
\begin{figure}[t!]
\centering
\includegraphics[width=\linewidth]{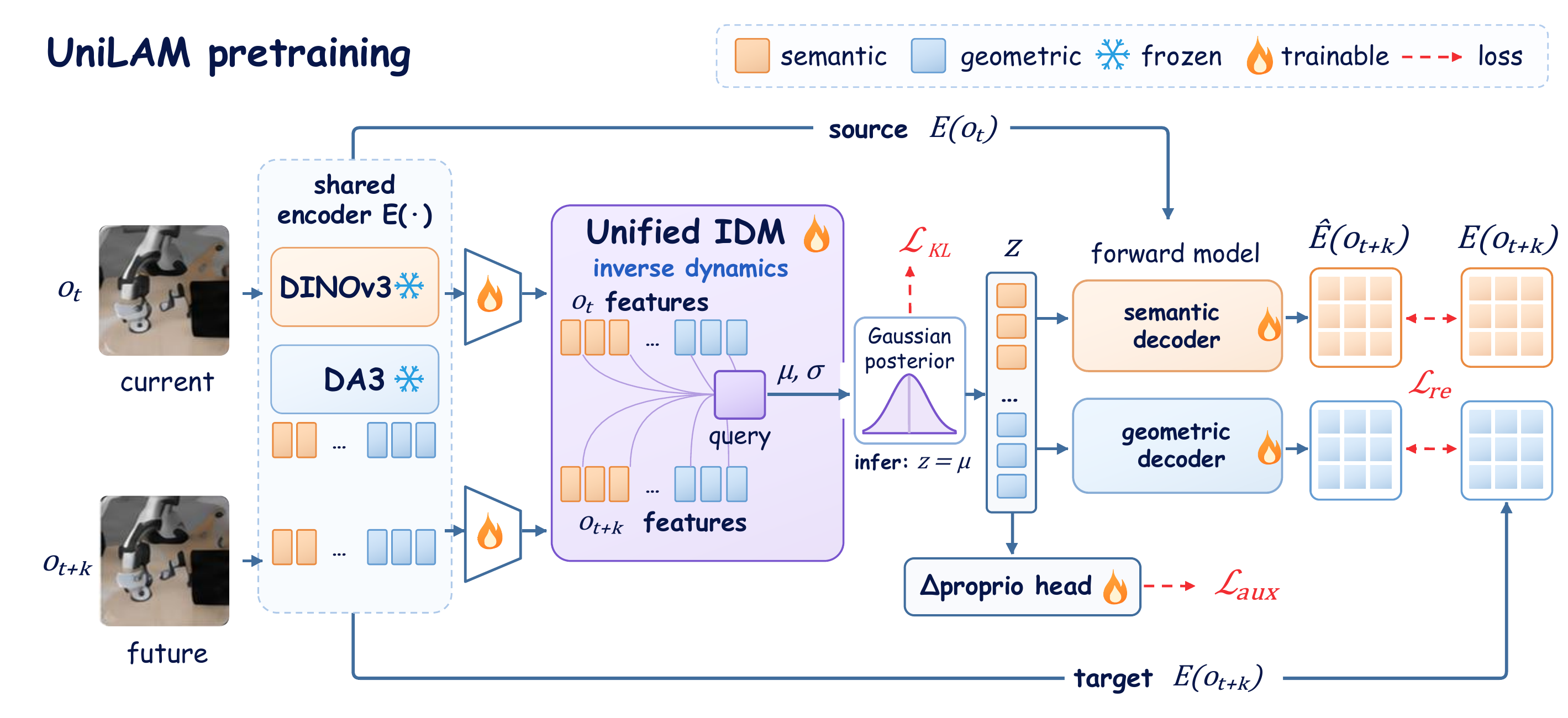}
\caption{UniLAM pretraining. Frozen DINOv3 and DA3 encoders provide semantic and geometric features, which a query-based unified IDM encodes into a variational transition code $z$. Conditioned on $z$ and current-frame features, modality-specific decoders reconstruct future teacher features, while an auxiliary head predicts proprioceptive change. Training combines reconstruction, KL, and auxiliary losses. The posterior mean $\bar{z}=\mu$ serves as the frozen policy-alignment target. Here, $k=\Delta$ in the text.}
\label{fig:unilam}
\end{figure}

%% file: sections/experiments.tex
\section{Experiments}
We organize our experiments to address three core questions: (1) \textit{Does DRAWAM significantly improve out-of-distribution (OOD) generalization while preserving competitive in-distribution (ID) performance?} (2) \textit{Do these robustness benefits effectively transfer to real-world physical manipulation?} (3) \textit{Which design choices are critical for optimal representation alignment?} Accordingly, we first detail the experimental setup, evaluate the method on simulation benchmarks, systematically ablate our core designs, and finally validate the policy in unconstrained real-world scenarios.

\subsection{Experimental Setup}

\subsubsection{Benchmarks.}
\textbf{LIBERO.}
The standard LIBERO benchmark~\citep{liu2023libero}
comprises four task suites: Spatial, Object, Goal,
and Long.
Each suite contains 10 tasks and 500 expert
demonstrations, yielding 40 tasks and 2,000
demonstrations in total.
We train our policies on the standard LIBERO
demonstration data.
Evaluation consists of 50 rollouts per task,
corresponding to 500 rollouts per suite and
2,000 rollouts per random seed.
We report task success rates for each suite
and the overall average across the four suites.
This benchmark assesses in-distribution task
performance and control capabilities.

\textbf{LIBERO-Plus.}
LIBERO-Plus~\citep{fei2025liberoplus} evaluates
manipulation skills under seven categories of
distribution shifts: camera viewpoint, robot initial-state,
language instruction, lighting, background, image noise,
and object layout.
Our policies are trained on standard LIBERO data and
directly evaluated on LIBERO-Plus without additional
training on its perturbed data.

The official evaluation script appends the perturbation
parameters to the language instruction; we instead feed the
original task instruction for all non-language categories and
the rewritten instruction for the language category.

Evaluation consists of 10,030 episodes per random seed,
and reported success rates are averaged over two seeds.

We report results for each perturbation category
and the overall average to characterize zero-shot
out-of-distribution robustness.

\textbf{Real-World Robot Deployment.}We evaluate DRAWAM and Fast-WAM-Joint on a 6-DoF
UR5 manipulator using two pick-and-place tasks:
placing a banana onto a green box and placing
an orange into a white box.
For each task, we collect 80 kinesthetic demonstration
trajectories under standard laboratory conditions,
with normal white lighting and a plain blue tabletop.
Evaluation includes normal conditions and two types
of unseen visual shifts.
For \emph{lighting shifts}, the standard ceiling lights
are switched off and replaced with intense blue
or purple LED illumination.
For \emph{texture shifts}, the plain tabletop is
replaced with either a red-and-white striped cloth
or a black-and-white striped cloth.
The policies are evaluated under these shifted
conditions without additional fine-tuning.
We conduct 20 rollouts per task under each condition,
and report success rates averaged across the two tasks.
This setting assesses whether the policies preserve
manipulation performance under real-world visual
distribution shifts.

\textbf{RoboTwin 2.0.}
RoboTwin 2.0~\citep{chen2025robotwin} is a simulation benchmark
for bimanual robotic manipulation with diverse tasks and
domain randomization.
We adopt a clean-to-random evaluation protocol: policies are
trained on demonstrations collected in clean environments
without domain randomization and directly evaluated in
randomized environments without additional fine-tuning.
The randomized setting introduces scene clutter, lighting
variations, background textures, and tabletop-height changes.
This protocol assesses zero-shot out-of-distribution
generalization under combined visual and environmental shifts.

\subsubsection{Detailed Description of Baselines}
\label{sec:appendix_baselines}

We organize our baseline comparisons around four experimental
settings: in-distribution manipulation, out-of-distribution
generalization, real-world deployment, and representation
alignment ablations.
The comparisons include external robotic policy baselines
and controlled alignment variants built upon Fast-WAM-Joint.
Fast-WAM and Fast-WAM-Joint serve as the direct baselines
for our action-only and joint video--action inference
settings, respectively.
The baselines used in each setting are described below.

\begin{itemize}
\setlength{\topsep}{4pt}
\setlength{\itemsep}{4pt}

\item \textbf{In-Distribution Manipulation on LIBERO.}
On the four standard LIBERO suites (Spatial, Object, Goal,
and Long), we compare against OpenVLA~\citep{kim2024openvla},
$\pi_0$~\citep{pi0_2024},
$\pi_{0.5}$~\citep{pi05_2025},
$\pi_0$-FAST~\citep{pertsch2025fastefficientactiontokenization},
UniVLA~\citep{bu2025univla},
WorldVLA~\citep{cen2025worldvla},
and Motus~\citep{bi2026motus}.
These methods provide reference performance across
vision-language-action and world-model-based policy approaches.
We additionally compare with Fast-WAM and Fast-WAM-Joint
from the Fast-WAM framework~\citep{yuan2026fast}.
Fast-WAM generates actions without explicitly generating
future video at inference time, whereas Fast-WAM-Joint
jointly denoises future visual latents and actions.
Their comparisons with DRAWAM-uncond and DRAWAM,
respectively, assess the effect of dynamic representation
alignment under the two inference paradigms.

\item \textbf{Out-of-Distribution Generalization on LIBERO-Plus.}
For zero-shot robustness evaluation, we compare against
UniVLA, OpenVLA-OFT~\citep{kim2025openvlaoft},
$\pi_0$, $\pi_0$-FAST, WorldVLA, Fast-WAM,
and Fast-WAM-Joint.
The evaluation covers the seven LIBERO-Plus perturbation
categories: camera viewpoint, robot initial-state, language
instruction, lighting, background, image noise, and object layout.
Our LIBERO-trained policies are evaluated on LIBERO-Plus
without additional training on its perturbed data.
The two Fast-WAM variants provide direct references for
assessing robustness improvements under action-only
and joint video--action inference.

\item \textbf{Real-World Robotic Manipulation.}
We use Fast-WAM-Joint as the direct baseline for deployment
on the UR5 manipulator.
The comparison covers two tasks: placing a banana onto
a green box and placing an orange into a white box.
Both methods are trained using demonstrations collected
under standard laboratory conditions and evaluated under
normal conditions, blue and purple lighting, and two
unseen patterned tabletop textures.
This comparison examines whether dynamic representation
alignment improves physical manipulation robustness
under visual distribution shifts.

\textbf{RoboTwin 2.0 Clean-to-Random Generalization.}
We compare against StarVLA
\citep{ye2026starvlaalphareducingcomplexityvisionlanguageaction},
GR00T-N1.7 \citep{bjorck2025gr00t},
LDA-1B \citep{lyu2026lda},
FastWAM \citep{yuan2026fast},
and LingBot-VA \citep{li2026longbot}.
We additionally evaluate DRAWAM on both FastWAM and LingBot-VA
to assess its applicability across different WAM backbones.

\end{itemize}

\subsubsection{Implementation Details.} We evaluate DRAWAM under two distinct inference paradigms. The first paradigm, akin to Fast-WAM \citep{yuan2026fast}, conditions solely on the initial video frame and directly denoises the action sequence. The second paradigm, following Fast-WAM-Joint, jointly denoises both future visual latents and robot actions. All model variants are built upon the pre-trained Wan2.2-5B \citep{wan2025wan} VideoDiT foundation model. For the LIBERO benchmarks \citep{liu2023libero}, the models are trained across 8 NVIDIA H100 GPUs with an effective batch size of 64. We strictly follow the standard evaluation protocols for each benchmark and report the task success rates. Furthermore, all representation alignment variants also adhere to the Fast-WAM-Joint paradigm, are trained using the aforementioned settings, and are evaluated on both LIBERO and LIBERO-Plus.

\subsection{Generalization in Simulation}

\begin{table}[t]
    \centering
    \begin{minipage}{\linewidth}
        \centering
        \caption{Success rates (\%) on LIBERO with 50 rollouts per task.
        The best overall result is bold.}
        \label{tab:libero_results}

        \DRATableStyle

        \begin{tabularx}{\linewidth}{@{}l*{6}{>{\centering\arraybackslash}X}@{}}
            \toprule
            \rowcolor{DRATableHead}
            \DRAHead{Method} & \DRAHead{Params} & \DRAHead{Spatial} & \DRAHead{Object} & \DRAHead{Goal} & \DRAHead{Long} & \DRAHead{Overall} \\
            \midrule
            OpenVLA       & 7B   & 84.7 & 88.4  & 79.2 & 53.7 & 76.5 \\
            $\pi_0$       & 3.3B & 96.8 & 98.8  & 95.8 & 85.2 & 94.1 \\
            $\pi_{0.5}$   & 3.3B & 98.8 & 98.2  & 98.0 & 92.4 & 96.9 \\
            $\pi_0$-Fast  & 3.3B & 96.4 & 96.8  & 88.6 & 60.2 & 85.5 \\
            UniVLA        & 7B   & 96.5 & 96.8  & 95.6 & 92.0 & 95.2 \\
            WorldVLA      & 7B   & 87.6 & 96.2  & 83.4 & 60.0 & 81.8 \\
            Motus         & 8B   & 96.8 & 99.8  & 96.6 & 97.6 & 97.7 \\
            \midrule
            Fast-WAM      & 6B   & 98.2 & 100.0 & 97.0 & 95.2 & 97.6 \\
            \rowcolor{mygreen}
            DRAWAM-uncond
                          & 6B   & 98.6 & 99.8  & 97.6 & 94.6 & 97.7 \\
            \midrule
            Fast-WAM-Joint & 6B   & 99.4 & 98.2  & 98.8 & 95.6 & 98.0 \\
            \rowcolor{mygreen}
            DRAWAM       & 6B   & 98.8 & 99.6  & 97.8 & 98.6
                          & \textbf{98.7} \\
            \bottomrule
        \end{tabularx}
    \end{minipage}
\end{table}
\textbf{Standard LIBERO.} We first evaluate the in-distribution (ID) performance on the standard LIBERO task suites. As shown in Table \ref{tab:libero_results}, DRAWAM-uncond maintains highly competitive performance across all suites, while the full DRAWAM further pushes the overall success rate of Fast-WAM-Joint from 98.0\% to 98.7\%, delivering a notable +3.0\% improvement in the most challenging LIBERO-Long suite (98.6\% vs. 95.6\%). Furthermore, DRAWAM exhibits remarkable absolute strength, establishing a new state-of-the-art (SOTA) overall success rate among all evaluated VLAs and WAMs. Strikingly, despite not utilizing any massive embodied pretraining data, our model confidently outperforms heavily pretrained powerhouses such as $\pi_0$ \citep{pi0_2024}, $\pi_{0.5}$ \citep{pi05_2025}, and Motus \citep{bi2026motus}. These results compellingly prove that explicitly isolating and aligning with dynamic latent actions does not disrupt the rich dynamics priors originally present in the pretrained video model; rather, it provides a more precise and stable control guidance for complex, long-horizon manipulation tasks.

\begin{table}[!htbp]
\centering
\caption{LIBERO-Plus success rates (\%). Bold and underlined values denote the best and second-best results, respectively. 
DRAWAM demonstrates significantly greater robustness against camera viewpoint shifts, background variations, and sensor noise.}
\label{tab:libero_plus_results}
\DRATableStyle

\begin{tabularx}{\linewidth}{@{}l*{8}{>{\centering\arraybackslash}X}@{}}
\toprule
\rowcolor{DRATableHead}
\DRAHead{Method} & \DRAHead{Cam.} & \DRAHead{Rob.} & \DRAHead{Lang.} & \DRAHead{Light} & \DRAHead{Back.} & \DRAHead{Noise} & \DRAHead{Lay.} & \DRAHead{Avg.} \\
\midrule
UniVLA  & 1.8 & 46.2 & 69.6 & 69.0 & 81.0 & 21.2 & 31.9 & 45.8 \\
OpenVLA-OFT & 56.4 & 31.9 & 79.5 & 88.7 & \textbf{93.3} & 75.8 & 74.2 & 71.4 \\
$\pi_0$ & 13.8 & 6.0 & 58.8 & 85.0 & \underline{81.4} & 79.0 & 68.9 & 56.1 \\
$\pi_0$-FAST & \underline{65.1} & 21.6 & 61.0 & 73.2 & 73.2 & 74.4 & 68.8 & 62.5 \\
WorldVLA  & 0.1 & 27.9 & 41.6 & 43.7 & 17.1 & 10.9 & 38.0 & 25.6 \\
\midrule

Fast-WAM & 50.9 & 75.7 & 66.7 & \underline{97.4} & 65.4 & 67.3 & \underline{79.3} & 71.8 \\

\rowcolor{mygreen} DRAWAM-uncond & \DRAScore{65.0}{+14.1} & \DRAScore{\underline{79.9}}{+4.2} & \DRAScore{77.1}{+10.4} & \DRAScore{\textbf{98.7}}{+1.3} & \DRAScore{74.2}{+8.8} & \DRAScore{\underline{83.4}}{+16.1} & \DRAScore{\textbf{80.6}}{+1.3} & \DRAScore{\underline{79.8}}{+8.0}\\

\midrule
Fast-WAM-Joint & 56.3 & 78.6 & \underline{91.5} & 89.9 & 55.3 & 71.1 & 75.5 & 74.0 \\
\rowcolor{mygreen} DRAWAM & \DRAScore{\textbf{67.0}}{+10.7} & \DRAScore{\textbf{83.5}}{+4.9} & \DRAScore{\textbf{95.4}}{+3.9} & \DRAScore{96.9}{+7.0} & \DRAScore{71.5}{+16.2} & \DRAScore{\textbf{90.9}}{+19.8} & \DRAScore{\textbf{80.6}}{+5.1} & \DRAScore{\textbf{83.7}}{+9.7} \\
\end{tabularx}
\end{table}

\textbf{LIBERO-Plus.} We next investigate the out-of-distribution (OOD) generalization capabilities on the LIBERO-Plus benchmark without any OOD fine-tuning. As presented in Table \ref{tab:libero_plus_results}, both variants of our method exhibit remarkable robustness. DRAWAM achieves the highest average success rate of 83.7\%, surpassing its direct baseline Fast-WAM-Joint by 9.7\%. DRAWAM-uncond reaches 79.8\%, outperforming the released Fast-WAM checkpoint by 8.0\%. Crucially, our method demonstrates exceptional resilience to severe visual shifts that typically confound generative models. For instance, under the Background and Noise variations, DRAWAM improves upon its baseline by 16.2\% and 19.8\%, respectively. While baseline WAMs easily confuse static appearance shifts with physical dynamics, our dynamic bottleneck effectively filters out these visual distractors. This validates our core hypothesis: isolating actionable transitions ($\Delta$) from visual entanglement significantly boosts zero-shot OOD robustness.

\textbf{Robotwin Clean to Random}

\begin{wraptable}{r}{0.55\textwidth}
    \vspace{-15pt} 
    \centering
    \caption{
        \textbf{Comparison on RoboTwin clean$\rightarrow$random}
        \citep{chen2025robotwin}.
    }
    \label{tab:robotwin_clean_random}
    \DRATableStyle
    
    \begin{tabularx}{\linewidth}{@{}l*{2}{>{\centering\arraybackslash}X}@{}}
        \toprule
        \rowcolor{DRATableHead}
        \DRAHead{Method} & \DRAHead{clean} & \DRAHead{random} \\
        \midrule

        StarVLA \citep{ye2026starvlaalphareducingcomplexityvisionlanguageaction}
            & 58.1 & 10.6 \\
        GR00T-N1.7 \citep{bjorck2025gr00t}
            & 43.6 & 20.7 \\
        LDA-1B \citep{lyu2026lda}
            & 53.0 & 12.3 \\
        FastWAM \citep{yuan2026fast}
            & 77.8 & 1.9 \\
        \rowcolor{mygreen}
        \quad + DRAWAM
            & 79.8 & 3.6 \\

        LingBot-VA \citep{li2026longbot}
            & 81.2 & 29.8 \\
        \rowcolor{mygreen}
        \quad + DRAWAM
            & \textbf{82.0} & \textbf{37.4} \\
        \bottomrule
    \end{tabularx}
    \vspace{-10pt} 
\end{wraptable}

As shown in Table~\ref{tab:robotwin_clean_random}, DRAWAM consistently improves performance on both FastWAM and LingBot-VA. For FastWAM, success rates increase from 77.8\% to 79.8\% under the clean setting and from 1.9\% to 3.6\% under the random setting. For LingBot-VA, DRAWAM improves clean success from 81.2\% to 82.0\% and random success from 29.8\% to 37.4\%, achieving a 7.6-percentage-point gain under domain randomization. These improvements demonstrate the applicability of dynamic representation alignment across different WAM backbones. By extending evaluation to bimanual manipulation under combined environmental perturbations, these experiments broaden the scope of our robustness evaluation and complement the LIBERO and LIBERO-Plus results, providing further evidence that dynamic representation alignment improves out-of-distribution generalization.

\subsection{Real-World Deployment}

\begin{table}[!htbp]
\centering
\caption{Success rates of real-world robotic manipulation under the Lighting Shift and Texture Shift settings. DRAWAM significantly outperforms Fast-WAM-Joint in OOD environments.}
\label{tab:real_world}
\DRATableStyle
\begin{tabularx}{\linewidth}{@{}l*{4}{>{\centering\arraybackslash}X}@{}}
\toprule
\rowcolor{DRATableHead}
\DRAHead{(a) Lighting Shift}
& \multicolumn{3}{c}{\textbf{Lighting Conditions}}
& \DRAHead{Avg.} \\
\cmidrule(lr){2-4}
& Normal (ID) & Blue (OOD) & Purple (OOD) & \\
\midrule
Fast-WAM-Joint
& 85.0 & 45.0 & 32.5 & 54.2 \\
\rowcolor{mygreen}
DRAWAM (Ours)
& \textbf{92.5} & \textbf{82.5} & \textbf{70.0}
& \textbf{81.7} \\
\midrule
\textcolor{DRATableInk}{\textit{Improvement (pp)}}
& \textit{+7.5} & \textit{+37.5} & \textit{+37.5}
& \textit{+27.5} \\
\midrule
\rowcolor{DRATableHead}
\DRAHead{(b) Texture Shift}
& \multicolumn{3}{c}{\textbf{Background Textures}}
& \DRAHead{Avg.} \\
\cmidrule(lr){2-4}
& Normal (ID) & Cloth A (OOD) & Cloth B (OOD) & \\
\midrule
Fast-WAM-Joint
& 85.0 & 32.5 & 37.5 & 51.7 \\
\rowcolor{mygreen}
DRAWAM (Ours)
& \textbf{92.5} & \textbf{75.0} & \textbf{77.5}
& \textbf{81.7} \\
\midrule
\textcolor{DRATableInk}{\textit{Improvement (pp)}}
& \textit{+7.5} & \textit{+42.5} & \textit{+40.0}
& \textit{+30.0} \\
\bottomrule
\end{tabularx}
\end{table}

\begin{figure}[t]
  \centering
  \includegraphics[width=\linewidth]{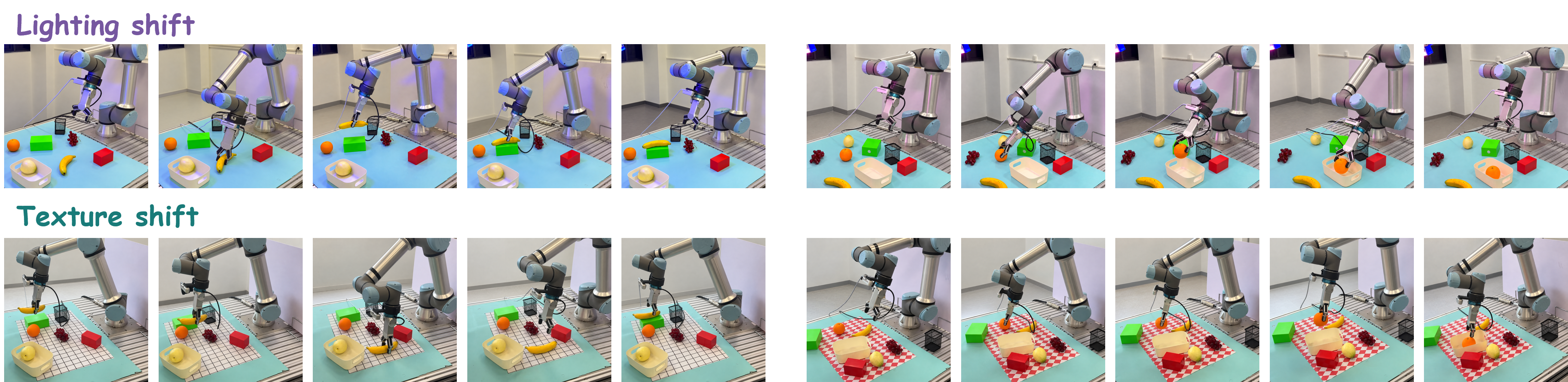}
    \caption{Real-world rollouts under lighting shifts and texture shifts.}
  \label{fig:vis}
\end{figure}

\textbf{Lighting Shifts.}
As shown in Table~\ref{tab:real_world}(a), lighting shifts
substantially degrade the performance of Fast-WAM-Joint.
Its success rate drops from 85.0\% under normal lighting
to 45.0\% and 32.5\% under blue and purple lighting,
respectively.
DRAWAM achieves 92.5\% under normal lighting and retains
success rates of 82.5\% and 70.0\% under the two OOD
conditions, outperforming Fast-WAM-Joint by 37.5 percentage
points in each case.
Averaged across all three lighting conditions, including
Normal (ID), DRAWAM achieves an 81.7\% success rate,
compared with 54.2\% for Fast-WAM-Joint, yielding a
27.5-percentage-point improvement.
These results support the effectiveness of dynamic
representation alignment for robust control under
lighting variations.

\textbf{Texture Shifts.}
We observe a similar trend under texture shifts
(Table~\ref{tab:real_world}(b)).
When the plain tabletop is replaced with unseen patterned
cloths, the success rate of Fast-WAM-Joint drops from
85.0\% under normal conditions to 32.5\% on Cloth A
and 37.5\% on Cloth B.
DRAWAM achieves 75.0\% and 77.5\% on the two OOD
textures, improving over Fast-WAM-Joint by 42.5 and
40.0 percentage points, respectively.
Averaged across all three conditions, including Normal (ID),
DRAWAM achieves an 81.7\% success rate, compared with
51.7\% for Fast-WAM-Joint, yielding a 30.0-percentage-point
improvement.
Together, these real-world results demonstrate improved
robustness to unseen lighting and background texture
variations in the evaluated manipulation tasks.

\subsection{Ablation Study}

\begin{table}[!htbp]
\centering
\caption{Ablation study on different alignment targets. ``ID'' denotes the in-distribution LIBERO benchmark (average success rate), while ``OOD'' details the out-of-distribution robustness across various perturbations in LIBERO-Plus.}
\label{tab:ablation}
\DRATableStyle
\begin{tabularx}{\linewidth}{@{}l*{8}{>{\centering\arraybackslash}X}>{\centering\arraybackslash\columncolor{DRATableHead}}X@{}}
\toprule
\rowcolor{DRATableHead}
\DRAHead{Alignment Target} & \textbf{ID} & \multicolumn{8}{c}{\textbf{OOD (LIBERO-Plus)}} \\
\cmidrule(lr){2-2} \cmidrule(lr){3-10}
 & \textbf{LIBERO} & Cam. & Rob. & Lang. & Light & Back. & Noise & Lay. & \textbf{Avg.} \\
\midrule
Baseline (No Alignment) & 98.0 & 56.3 & 78.6 & 91.5 & 89.9 & 55.3 & 71.1 & 75.5 & 74.0 \\
\midrule
\rowcolor{DRATableGroup}
\multicolumn{10}{l}{\textcolor{DRATableInk}{\textit{Static Feature Alignment}}} \\
DINO Feature & 98.4 & 63.5 & 87.8 & 94.1 & 91.0 & 67.8 & 76.1 & 77.8 & 79.7 \\
DA3 Feature & 98.4 & 71.4 & 88.1 & 93.3 & 92.1 & 64.0 & 63.2 & 73.4 & 77.9 \\
\midrule
\rowcolor{DRATableGroup}
\multicolumn{10}{l}{\textcolor{DRATableInk}{\textit{Dynamic Latent Action Alignment}}} \\
DINO Latent Action & \textbf{98.7} & 61.5 & 89.7 & 95.3 & 92.3 & 70.5 & 81.4 & 74.6 & 80.8 \\
DA3 Latent Action & 98.5 & 69.2 & 90.3 & 95.0 & 91.2 & 67.2 & 67.6 & 75.7 & 79.5 \\
Optical Flow & 98.5 & 66.5 & 90.0 & 94.5 & 90.5 & 66.4 & 72.7 & 75.4 & 79.4 \\
Dual Latent Action & 98.0 & 65.8 & 78.6 & 94.0 & 89.5 & 59.0 & 76.5 & 71.6 & 76.4 \\
\rowcolor{mygreen} Uni-Latent Action (Ours) & \textbf{98.7} & 67.0 & 83.5 & 95.4 & 96.9 & 71.5 & 90.9 & 80.6 & \textbf{83.7} \\
\end{tabularx}
\end{table}

To systematically deconstruct the representation design space of WAMs and isolate the contributions of our design choices, we conduct an ablation study on the alignment targets across the ID and OOD benchmarks. As shown in Table \ref{tab:ablation}, we analyze the empirical results from three critical dimensions, revealing the core insights behind our method:

\textbf{Dynamic Latent Actions vs. Static Future Features.} We first validate our core hypothesis. As shown in Table~\ref{tab:ablation}, replacing static future features with dynamic latent actions improves the average OOD success rate from 79.7\% to 80.8\% for DINO and from 77.9\% to 79.5\% for DA3, while maintaining or improving ID performance. These results support the advantage of modeling dynamic transitions over predicting static future features in the evaluated settings. High-dimensional static representations are intrinsically harder to predict and force models to entangle control with task-irrelevant visual rendering. In contrast, dynamic latent actions reside in a low-dimensional manifold, making them much easier to predict. They serve as a physics-informed information bottleneck, discarding static appearance biases and compelling the policy to focus entirely on actionable core kinematics.

\textbf{Comparison of Different Representations.} Next, we investigate the properties of semantic, geometric, and optical flow representations. We find that, as shown in Table \ref{tab:ablation}, the DINO latent action model explicitly captures high-level, object-centric correspondences that are inherently invariant to superficial appearance shifts (e.g., lighting or backgrounds). Conversely, dense geometric features like DA3 encode crucial 3D spatial relationships, helping DA3-LAM reach 69.2\% under camera viewpoint shifts. However, their reliance on low-level visual cues (e.g., edges and shadows) makes pure geometric alignment fragile under extreme domain perturbations. Optical flow also provides effective motion supervision, raising the average success rate on LIBERO-Plus from 74.0\% to 79.4\%. Under image noise, however, optical flow achieves 72.7\%, trailing DINO-LAM and UniLAM by 8.7 and 18.2 percentage points, respectively.

\textbf{Dual vs. Unified Transition Targets.}
Although semantic and geometric transitions offer complementary benefits, directly aligning the policy with both targets does not necessarily improve performance. As shown in Table~\ref{tab:ablation}, dual latent action alignment achieves an OOD success rate of 76.4\%, below both semantic-only (80.8\%) and geometry-only (79.5\%) alignment. 
One possible explanation is that DINO \citep{simeoni2025dinov3} and DA3 \citep{lin2025depth} operate in distinct latent spaces, and requiring a single downstream policy to simultaneously minimize two different transition objectives may increase optimization difficulty and instability, hindering the integration of complementary information.
UniLAM instead combines semantic and geometric transition information into a shared latent code before policy alignment, reducing the need for the policy to reconcile separate supervision signals. This design achieves an OOD success rate of 83.7\%, outperforming both separate-target supervision and either single-modality variant.

\begin{figure}[t]
  \centering
  \includegraphics[width=\linewidth]{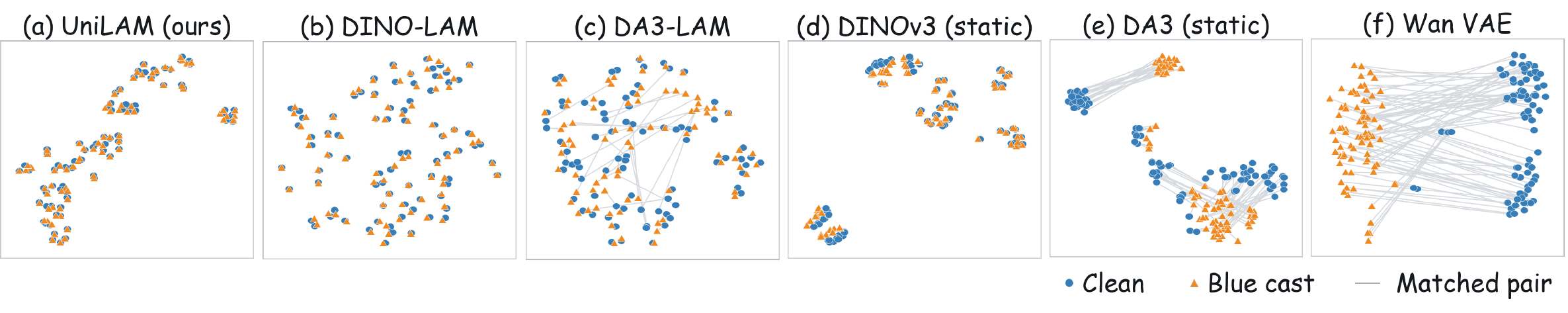}
\caption{Representation stability under a blue color cast. UniLAM achieves the highest representation stability.}
  \label{fig:tsne_appearance}
\end{figure}


\textbf{Representation Analysis.}
We examine representation stability under a controlled blue color cast.
As shown in Figure~\ref{fig:tsne_appearance}, UniLAM preserves
close correspondence between clean and perturbed observations.
In the original feature space, it achieves a mean paired cosine
similarity of 0.993 and normalized drift of 0.115, compared with
0.982/0.154 for DINO-LAM and 0.814/0.508 for DA3-LAM.
These results support the stability of the unified latent
representation under the tested appearance perturbation.

%% file: sections/conclusion.tex
\section{Conclusion}
In this paper, we presented \textbf{DRAWAM}, a framework that improves the robustness of World-Action Models through dynamic representation alignment. Our study of the representation design space supports the effectiveness of latent transition targets for OOD generalization and highlights the complementary benefits of semantic and geometric information. To integrate these benefits, we introduced \textbf{UniLAM}, which learns a shared latent action from semantic and geometric transitions and provides a unified alignment target for learnable queries in the policy's action stream. Experiments on LIBERO and LIBERO-Plus demonstrate strong in-distribution performance and improved zero-shot OOD robustness, while real-world evaluations further show robustness to unseen lighting and background texture variations. These results support dynamic representation alignment as a promising approach to robust robotic manipulation under visual distribution shifts.